\documentclass[11pt]{article}
\usepackage[margin=1in]{geometry}
\usepackage[utf8]{inputenc}
\usepackage[T1]{fontenc}
\usepackage{lmodern}
\usepackage{amsmath,amssymb}
\usepackage{graphicx}
\usepackage{float}
\usepackage[labelformat=empty,font=small]{caption}
\usepackage{longtable,booktabs,array}
\usepackage{calc}
\usepackage{etoolbox}
\AtBeginEnvironment{longtable}{\scriptsize\setlength{\tabcolsep}{2pt}}
\usepackage{enumitem}
\usepackage{microtype}
\usepackage[hidelinks,breaklinks]{hyperref}
\usepackage{url}
\setlist[enumerate]{itemsep=2pt,topsep=4pt}
\title{\textbf{Locating is not repairing: A pre-registered test of targeted low-rank edits in small language models answering medical examination questions}}
\author{Anthonio Oladimeji Gabriel$^{1,*}$ \and Dimeji Olawuyi$^{1,2}$
\and Oloruntoba Ajayi$^{1}$ \and Temilola Aderemi$^{1,2}$}
\date{$^{1}$\,\`{I}y\`{a}w\'{o} Health, Ibadan, Oyo State, Nigeria\\[2pt]
$^{2}$\,College of Medicine, University of Ibadan, Ibadan, Oyo State, Nigeria\\[6pt]
$^{*}$\,Corresponding author: \texttt{oladimejianthonio@iyawo.org}\\[10pt]\today}
\begin{document}
\maketitle
\begin{abstract}
Interpretability methods can identify the parts of a language model that a behaviour depends on, and parameter-efficient methods can change a model by training a small number of weights. Together they suggest a ``locate, then repair'' strategy: find the parts that a task needs, then edit only those. We tested whether this strategy outperforms the same edit placed at random. Using two small open base models, Qwen2.5-1.5B and SmolLM2-1.7B, and four-option questions from the MedQA medical licensing examination dataset, we pre-registered every hypothesis, decision rule and stopping rule before any edit was trained. Layers were located by mean-ablation and confirmed on held-out MedQA and MedMCQA questions. Reversible low-rank edits were then trained on the located weight matrix using 300 labelled questions and compared with identical edits at randomly chosen layers, against a measured noise floor of about two accuracy points. Localization did not find a concentrated set of layers: the three most important layers carried 42\% of the ablation effect in Qwen2.5-1.5B and 27\% in SmolLM2-1.7B. None of seven targeted edits, across two pre-registered rounds, passed the decision rule. Edits that trained raised accuracy on their own training questions from 0.43 to as much as 0.96 but left held-out accuracy within the noise. The best targeted edit gained 0.022 (95\% interval $-$0.012 to 0.056), and in the second round a randomly placed three-layer edit gained more than the targeted one. All 22 edits were exactly reversible, and the locked test set was never used. In this setting, knowing where a task is computed did not show where to repair it, and small-data edits memorised rather than generalised wherever they were placed. Claims that localization guides model editing should be tested against random placement of the same edit and against a stated noise floor.
\end{abstract}

\section{Introduction}\label{introduction}

Large language models are increasingly evaluated for medical use, and the largest systems now achieve high scores on licensing-style examinations {[}1--3{]}. A systematic review of 519 such evaluations found that 44.5\% assessed medical knowledge, typically through licensing-examination questions, and that only 5\% used real patient-care data {[}4{]}. Small open models, with one to two billion parameters, are relevant where computing resources and connectivity are limited, and several are openly available {[}5--7{]}. They are also less accurate. A practical question follows: can a small model be improved on a narrow medical task cheaply, from few labelled examples, and in a way that can be inspected and undone?

Two research areas suggest an answer. Interpretability methods that intervene on a model's internal activations have attributed behaviours to particular layers, neurons and circuits {[}8--12{]}, and some of these attributions have been used directly to edit models {[}8,13,14{]}. Parameter-efficient fine-tuning, separately, shows that training a few low-rank matrices can change model behaviour with little data and computation {[}15--17{]}. Combined, these suggest a strategy we call \emph{locate, then repair}: identify the parts of the model that a task depends on, then train a small, reversible edit on those parts alone. The appeal is control. An edit confined to a known component should be easier to audit, less likely to damage unrelated abilities {[}18,19{]}, and cheaper than retraining.

The strategy depends on an assumption that recent work has questioned. In factual recall, localization by causal tracing did not indicate which layer was best to edit {[}20{]}. In unlearning, the parameters that needed to change were not strictly those that localization identified {[}21{]}. When edits were optimised at a given location, edits at random locations could be as effective as aligning the whole model {[}22{]}. Localization itself depends on methodological choices {[}23,24{]} and can produce misleading attributions {[}25{]}. Other work, however, reports that the choice of which layers to adapt does matter for fine-tuning {[}26,27{]}. These studies differ in task, type of edit and amount of data, and few compare a targeted edit with an otherwise identical edit at a random location while also reporting how much the evaluation itself varies.

We therefore asked a narrow question and fixed the answer's criteria in advance. For small open models answering medical multiple-choice questions, does a low-rank edit placed at a layer identified by localization raise held-out accuracy more than the same edit placed at a randomly chosen layer? Following proposals for pre-registration in natural language processing {[}28{]}, we froze the hypotheses, decision rule and stopping rule before training any edit, and we report every edit that was trained. The study involves no patients and makes no clinical claim. Accuracy on a four-option examination is not a measure of clinical safety.

\section{Materials and methods}\label{materials-and-methods}

\subsection{Study design and pre-registration}\label{study-design-and-pre-registration}

The study had three phases: measuring how much the evaluation varies without any change to the model (Phase 1), locating task-critical layers (Phase 2), and training and testing edits (Phase 3), followed by one bounded second round of Phase 3 (Fig 1). The pre-registration was frozen on 21 November 2026, before any model was scored. It was amended six times, each time before the step that the amendment governed, and each version was tagged in the project repository (tags \texttt{prereg-A-v1} to \texttt{prereg-A-v1.6}). All amendments and deviations are reported below under ``Amendments and deviations''.

\begin{figure}
\centering
\includegraphics[width=1\linewidth,height=\textheight,keepaspectratio,alt={Fig 1. Study design and decision points. The three phases, the two rounds of edits and the pre-registered decision rule (``gate'') after each round. The locked test set (dashed) was to be scored once only if an edit passed a gate. No edit passed, so it was never scored.}]{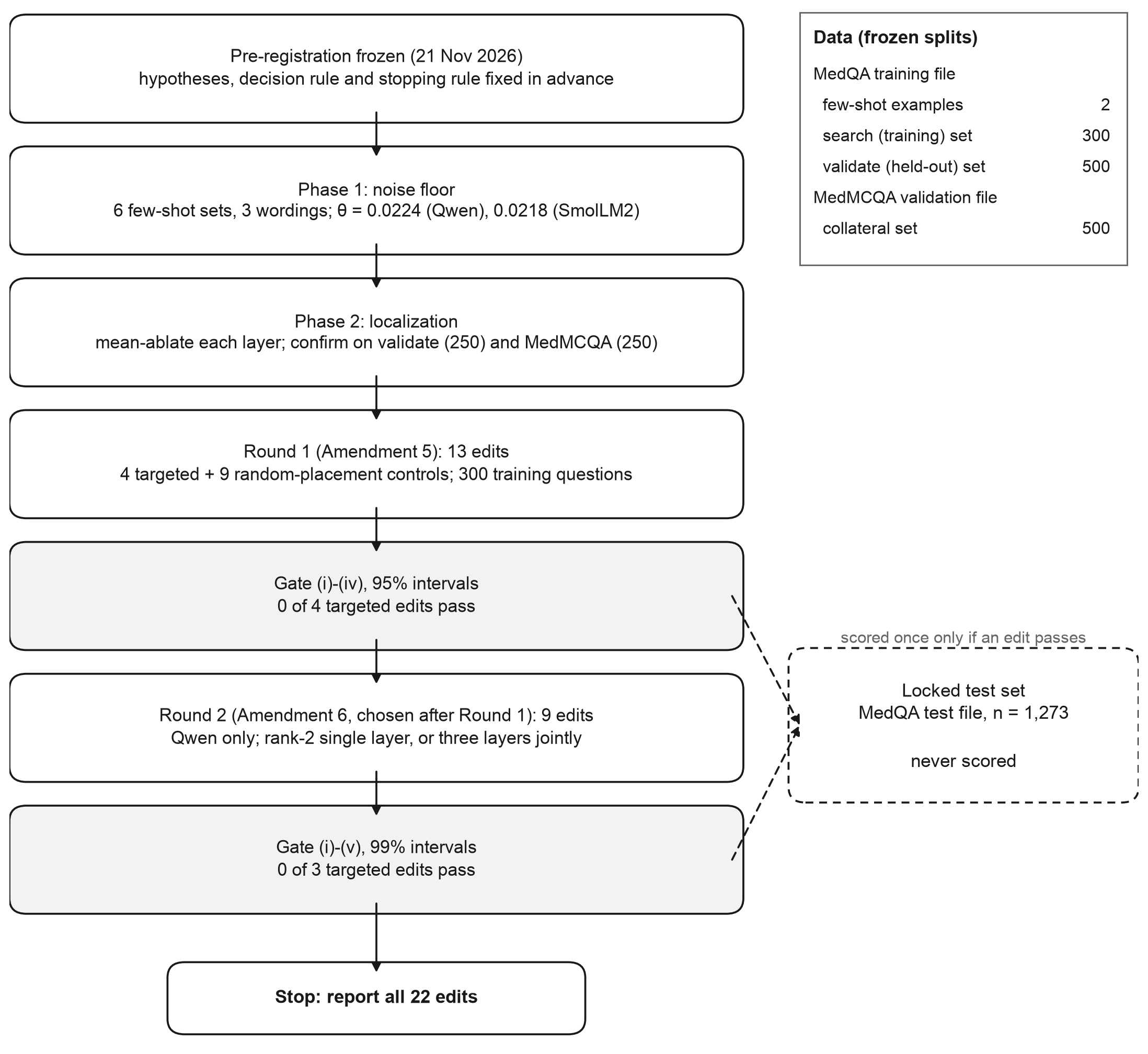}
\caption{\textbf{Fig 1. Study design and decision points.} The three phases, the two rounds of edits and the pre-registered decision rule (``gate'') after each round. The locked test set (dashed) was to be scored once only if an edit passed a gate. No edit passed, so it was never scored.}
\end{figure}

\subsection{Models and data}\label{models-and-data}

We used the base, non-instruction-tuned versions of Qwen2.5-1.5B, which has 28 transformer layers {[}5{]}, and SmolLM2-1.7B, which has 24 {[}6{]}. Both were run in bfloat16 precision on a single laptop with 16 GB of unified memory. The task was the English four-option version of MedQA, which contains questions drawn from United States medical licensing examinations {[}29{]}. From the official training file we drew, once and with a fixed seed, two few-shot examples, a 300-question \emph{search} set used for localization and for training edits, and a disjoint 500-question \emph{validate} set used for held-out evaluation. The official test file (n = 1,273) was set aside as a locked test set. As a second, collateral evaluation we used 500 questions from the validation file of MedMCQA, a dataset of medical entrance-examination questions {[}30{]}, with two few-shot examples from its training file. Because MedMCQA is itself medical, it detects damage to other medical questions but not to non-medical abilities.

\subsection{Scoring and the noise floor}\label{scoring-and-the-noise-floor}

Each question was presented with a fixed two-shot prompt. Without generating text, we read the model's next-token scores for the letters A to D and took the highest as its answer. Examination-style multiple-choice tests are widely used to measure knowledge in language models {[}1,31{]}, and scoring through option letters is known to be affected by a model's prior preference for particular letters {[}32{]}, for which we included a control (see ``Controls''). Chance accuracy is 25\%.

Before any model was changed, we measured how far accuracy moves for reasons unrelated to the model's weights. We re-scored the search set with six alternative pairs of few-shot examples and with three rewordings of the prompt. We defined the noise floor, $\\theta$, as the larger of the binomial standard error of validate accuracy and the standard deviation of search accuracy across the six few-shot pairs. This gave $\\theta$ = 0.0224 for Qwen2.5-1.5B and $\\theta$ = 0.0218 for SmolLM2-1.7B. A change smaller than $\\theta$ was not counted as an effect.

Two implementations of the scorer were used. The first scored questions in fixed batches; the second cached the shared few-shot prefix and grouped questions by length, which cut scoring time per question by about two-thirds. Localization (Phase 2) used the first; all edits (Phase 3) used the second and were compared only with baselines from the second. The two were never mixed within a comparison.

\subsection{Localization}\label{localization}

For each layer, we replaced the outputs of its attention block and its MLP block with their mean over the search questions, a procedure known as mean-ablation, and recorded the resulting drop in accuracy on a fixed slice of the search set (100 questions for Qwen2.5-1.5B and 200 for SmolLM2-1.7B). The three layers with the largest drops became candidates, with ties broken towards the lower layer index. We summarised how concentrated the effect was as the share of the total drop carried by the three candidates, with a bootstrap interval, against a pre-set threshold of 50\%. Candidates were then confirmed on the first 250 validate questions, against three randomly chosen layers, and checked for replication on the first 250 MedMCQA questions. For Qwen2.5-1.5B we also decomposed the logit margin of the correct answer into each layer's direct contribution. Localization was exploratory. Nine layers were tested per model without correction for multiple comparisons.

\subsection{The edit}\label{the-edit}

An edit added a low-rank update to one weight matrix of one layer through a forward hook, so that the matrix W acted as W + ($\\alpha$/r)BA, where A and B are trainable matrices of rank r and $\\alpha$ is a scaling constant (Fig 2). The model's own weights were never changed, so removing the hook restored the original model. In the first round, edits had r = 8 and $\\alpha$ = 16, which is 83,968 trainable parameters on the MLP output matrix of a Qwen2.5-1.5B layer. Edits were trained on the 300 search questions only, using cross-entropy over the four letter scores, the AdamW optimiser without weight decay, a batch size of 8, three epochs and random seed 0. The learning rate was 5 $\\times$ 10$^{-4}$. A rule fixed in advance raised it to 10$^{-3}$ for all edits of a model if the first targeted edit's training loss fell by less than 10\%. This rule was triggered for SmolLM2-1.7B. The pre-registration specified ``no new training dataset'', which we interpreted as no new corpus; the edits therefore used the same 300 labelled questions as localization. Any improvement should be read as what 300 labelled examples can achieve through a few parameters.

\begin{figure}
\centering
\includegraphics[width=1\linewidth,height=\textheight,keepaspectratio,alt={Fig 2. The reversible low-rank edit. Left: the 28 layers of Qwen2.5-1.5B, with the targeted layers chosen by localization (black) and the layers used for random-placement controls in the first round (hatched). Right: the edit applied to one weight matrix. The trainable path (A, B) is added through a forward hook, and the frozen weight W is never modified, so removing the hook restores the original model exactly.}]{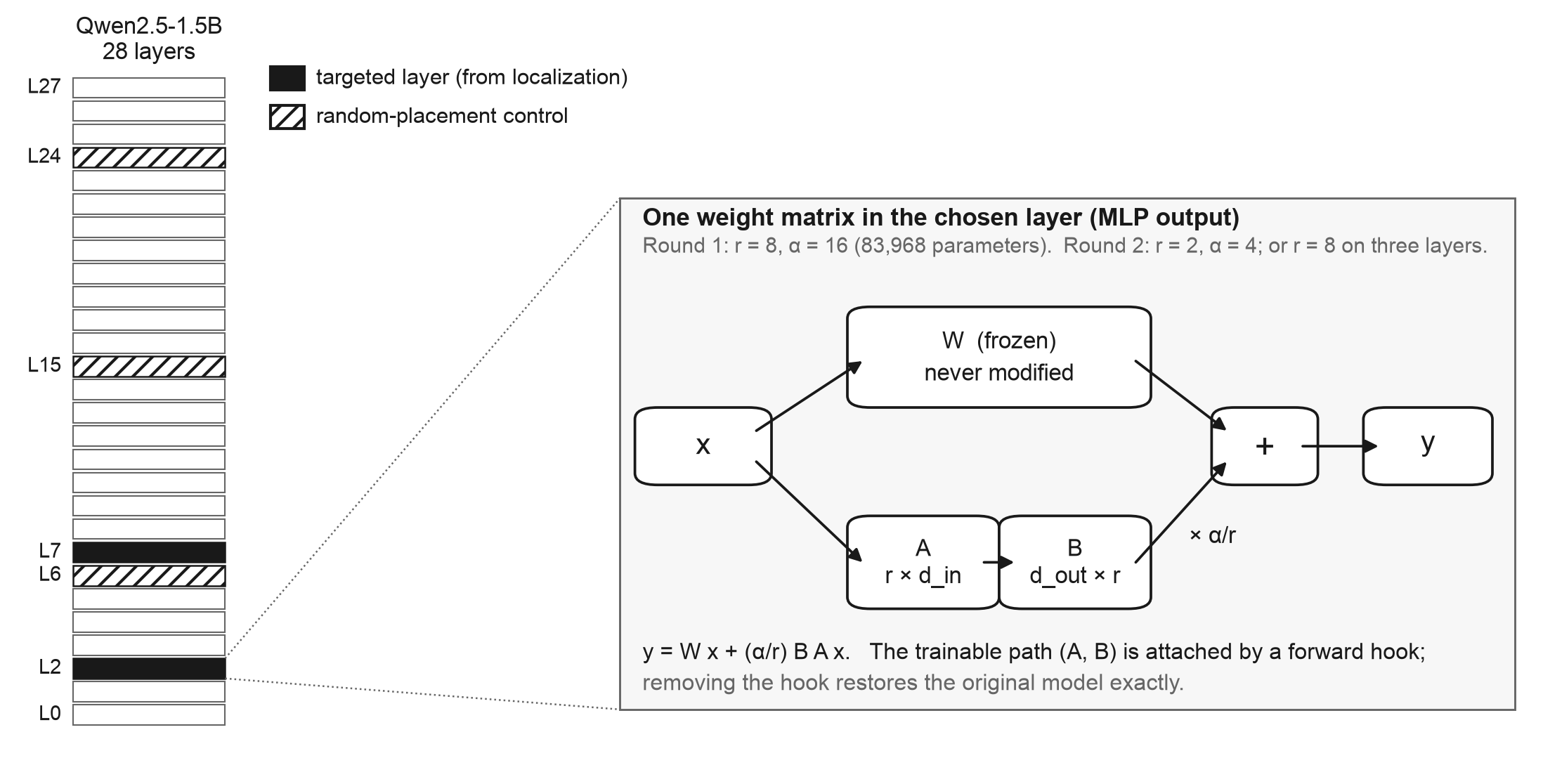}
\caption{\textbf{Fig 2. The reversible low-rank edit.} Left: the 28 layers of Qwen2.5-1.5B, with the targeted layers chosen by localization (black) and the layers used for random-placement controls in the first round (hatched). Right: the edit applied to one weight matrix. The trainable path (A, B) is added through a forward hook, and the frozen weight W is never modified, so removing the hook restores the original model exactly.}
\end{figure}

\subsection{Controls}\label{controls}

Three controls were fixed in advance. First, for each targeted matrix type we trained identical edits at three non-candidate layers chosen with a fixed seed. Comparing a targeted edit with the best of these random-placement controls tests whether the location contributes anything beyond the edit itself. Second, because language models prefer some answer letters over others {[}32,33{]}, an apparent gain could come from correcting that preference rather than from new knowledge. As a free comparison, we fitted four per-letter offsets (one fixed at zero) to the unedited model's stored search scores by minimising cross-entropy, and applied them to the validate and MedMCQA scores. The pre-registration stated only that the offsets would be ``fitted''; minimising cross-entropy was our choice. Third, an edit was considered to have trained only if its training loss fell by at least 10\% between the first and last epoch. In the first round this check triggered the learning-rate rule and was reported alongside each result; in the second round it became a formal criterion of the decision rule.

\subsection{Decision rule and statistical analysis}\label{decision-rule-and-statistical-analysis}

Every comparison used a paired bootstrap over questions (10,000 resamples, seed 0) applied to the per-question correctness of an edited model and the stored unedited model, treating questions as the sampling unit {[}34{]}. A targeted edit passed only if all of the following held: (i) its validate gain over the unedited model exceeded $\\theta$ and its interval excluded zero; (ii) its validate accuracy exceeded that of the best random control of the same matrix type, with the interval of the difference excluding zero; (iii) its MedMCQA accuracy did not fall below the unedited model's by more than $\\theta$; and (iv) its gain exceeded the gain from letter calibration. The first round used 95\% intervals. Because five targeted Qwen2.5-1.5B edits were ultimately judged on the same validate set, the second round used 99\% intervals (approximately 0.05 divided by 5). Only an edit that passed would have been scored, once, on the locked test set. Analyses used Python 3.13.9, PyTorch 2.13.0, Hugging Face Transformers 5.15.0, NumPy 2.5.2 and SciPy 1.18.0. Code, frozen data splits, per-edit results and the dated pre-registration will be deposited in a public GitHub repository, archived on Zenodo with a DOI, before publication.

\subsection{Second round}\label{second-round}

The first round produced no passing edit. We then pre-registered one bounded second round, restricted to Qwen2.5-1.5B. Because its design was chosen after the first round's results were known, it is not an independent test, and the first round remains the primary result. Variant A repeated the single-matrix edit with r = 2, $\\alpha$ = 4 and two epochs, which leaves less capacity to memorise, on layer 2 or layer 7, against random layers 6, 15 and 24. Variant B trained one joint edit on the MLP output matrices of layers 2, 5 and 7 (r = 8 each, 251,904 parameters, three epochs), against three disjoint random sets of three layers drawn with seed 31 (layers 0, 4 and 18; 1, 6 and 15; and 10, 23 and 25). The decision rule added criterion (v), that the edit had trained, and floored the calibration gain at zero. Any further round required a new and separate decision.

\subsection{Audit, amendments and deviations}\label{audit-amendments-and-deviations}

After each edit was trained and scored, we removed it and checked that the model's outputs on a set of probe questions, and a fingerprint of its weights, were identical to those of the unedited model.

The first amendment added the noise floor, a fixed-prompt rule, the calibration control and a correction for multiple comparisons, among other changes. The second adopted MedMCQA as the collateral set. The third repeated the SmolLM2-1.7B localization on a different fixed slice of questions, because unedited accuracy on the first slice was at chance, a flaw in our design; the original result is retained. The fourth adopted the faster scorer. It met its pre-set agreement threshold for Qwen2.5-1.5B (98.3\% and 97.2\% agreement with the first scorer on the search and validate sets) but not for SmolLM2-1.7B (95.3\% and 95.2\% against a 97\% threshold). Under a rule fixed before the check, we then measured how often the first scorer agreed with itself when only the composition of batches changed. This gave 97.0\% and 95.7\% for SmolLM2-1.7B, and 100\% and 98.7\% for Qwen2.5-1.5B, and by that rule the faster scorer was accepted. This relaxed a threshold we had set ourselves, after seeing data. The fifth amendment fixed the edit protocol and the sixth fixed the second round. One run was interrupted when the computer entered sleep; completed edits were kept and the incomplete one was re-run from the start. The calibration fit and the first round's analysis code were written after those edits ran, from the frozen text of the decision rule. The second round's analysis code was written and tested on first-round data before the second round ran.

\subsection{Ethics statement}\label{ethics-statement}

The study used only public question-answering datasets and publicly released models. No human participants, patient data or deployed clinical systems were involved, so ethics approval was not required.

\section{Results}\label{results}

\subsection{The noise floor was as large as the effects of interest}\label{the-noise-floor-was-as-large-as-the-effects-of-interest}

With the faster scorer, unedited accuracy was 0.430 on the search set, 0.410 on the validate set and 0.496 on MedMCQA for Qwen2.5-1.5B, and 0.353, 0.386 and 0.384 for SmolLM2-1.7B. Replacing only the two few-shot examples moved Qwen2.5-1.5B's search accuracy between 0.413 and 0.470 and changed between 12\% and 22\% of its answers (Fig 3). Rewording the prompt changed between 7\% and 23\% of answers. For SmolLM2-1.7B, few-shot changes moved accuracy between 0.327 and 0.360 and changed between 19\% and 32\% of answers. Large swings of this kind under prompt changes are consistent with earlier reports {[}33,35{]}. With $\\theta$ of about 0.022 and 500 validate questions, the 95\% intervals on paired differences that we observed spanned roughly $\\pm$0.03 to $\\pm$0.05, so only improvements of several percentage points were detectable.

\begin{figure}
\centering
\includegraphics[width=1\linewidth,height=\textheight,keepaspectratio,alt={Fig 3. Prompt choices alone move accuracy by several points. Accuracy on the search set (n = 300) when only the few-shot examples (filled circles) or the wording of the prompt (open squares) were changed, plotted against the percentage of answers that changed relative to the default prompt. The horizontal line is the default prompt's accuracy, scored with the first scorer, and the grey band is $\\pm$$\\theta$.}]{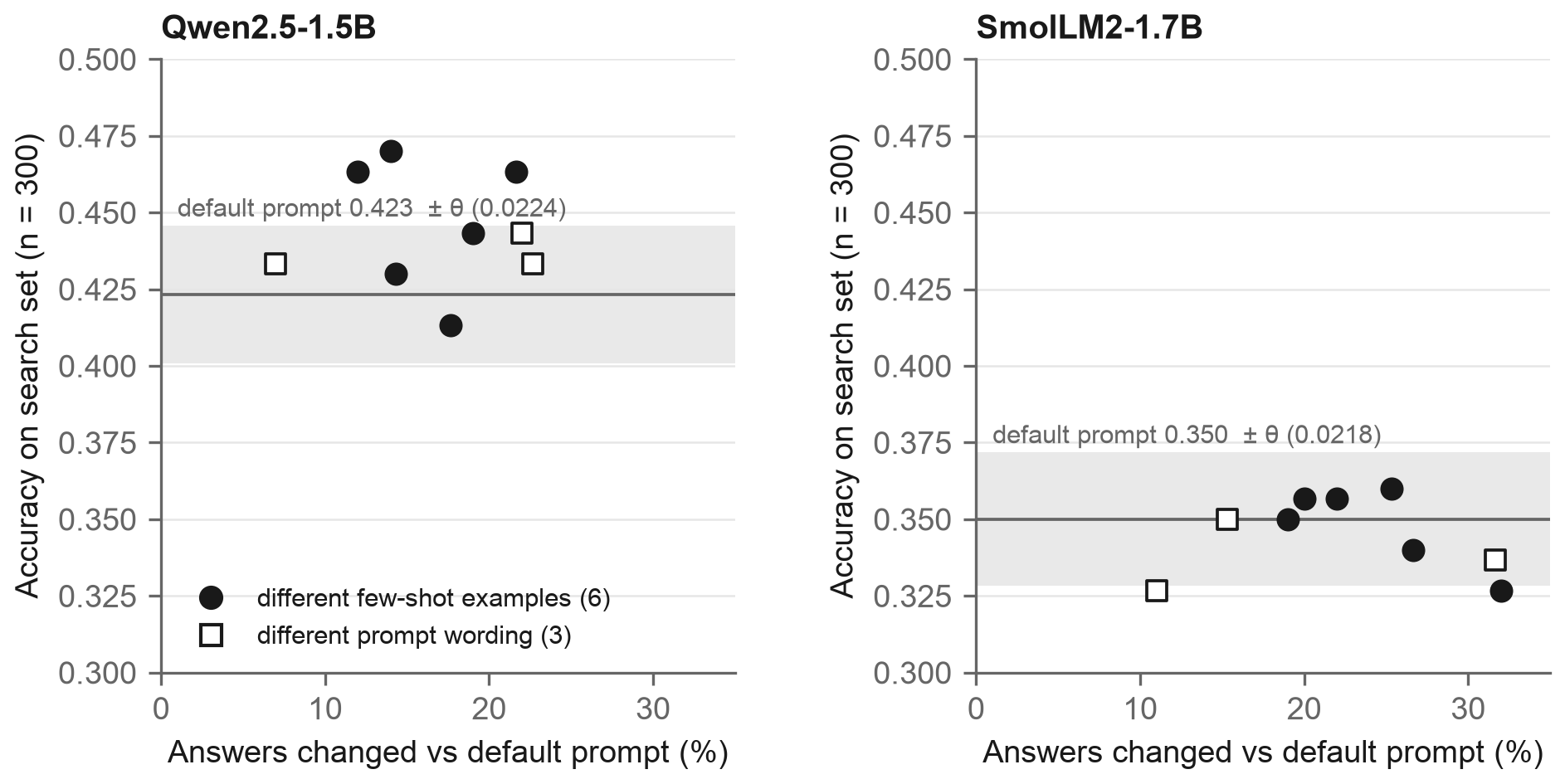}
\caption{\textbf{Fig 3. Prompt choices alone move accuracy by several points.} Accuracy on the search set (n = 300) when only the few-shot examples (filled circles) or the wording of the prompt (open squares) were changed, plotted against the percentage of answers that changed relative to the default prompt. The horizontal line is the default prompt's accuracy, scored with the first scorer, and the grey band is $\\pm$$\\theta$.}
\end{figure}

\subsection{Localization found task-critical layers but no concentrated set}\label{localization-found-task-critical-layers-but-no-concentrated-set}

In Qwen2.5-1.5B, ablating layer 2 lowered validate accuracy by 0.188 (95\% interval 0.108 to 0.268) and MedMCQA accuracy by 0.224 (0.140 to 0.308) (Fig 4). The effect lay in the layer's MLP block (0.184; 0.104 to 0.260) rather than its attention block (0.004). Layer 7 had a smaller effect (0.084 on validate and 0.060 on MedMCQA), and layer 5 did not confirm (0.044; $-$0.016 to 0.108). The three candidate layers carried 42\% of the total ablation effect (29\% to 78\%), compared with 11\% if the effect were spread evenly, so by our pre-set threshold the dependence was not concentrated. One random control layer, layer 17, had no effect on validate accuracy (0.004) but lowered MedMCQA accuracy (0.076; 0.008 to 0.144), showing that ablation effects are not specific to the target task.

In SmolLM2-1.7B, measured on the repeated slice (n = 200; unedited accuracy 0.395), the three candidates carried 27\% of the effect (22\% to 42\%; 12.5\% if spread evenly). Layers 17, 16 and 0 lowered validate accuracy by 0.096, 0.084 and 0.116. Only layer 17 replicated on MedMCQA (0.128; 0.048 to 0.204), so it became the target. Within layer 17, ablating the attention block had the larger effect (0.068) and the MLP block the smaller (0.012). The two models shared no localized structure.

\begin{figure}
\centering
\includegraphics[width=1\linewidth,height=\textheight,keepaspectratio,alt={Fig 4. Layer ablation profiles show task-critical layers but no concentrated set. Drop in accuracy (percentage points) when each layer was mean-ablated, for Qwen2.5-1.5B (top, n = 100 search questions) and SmolLM2-1.7B (bottom, n = 200). Blue bars are the three candidate layers; orange bars are the random layers used as controls in the confirmation step. Negative values mean accuracy rose when the layer was ablated.}]{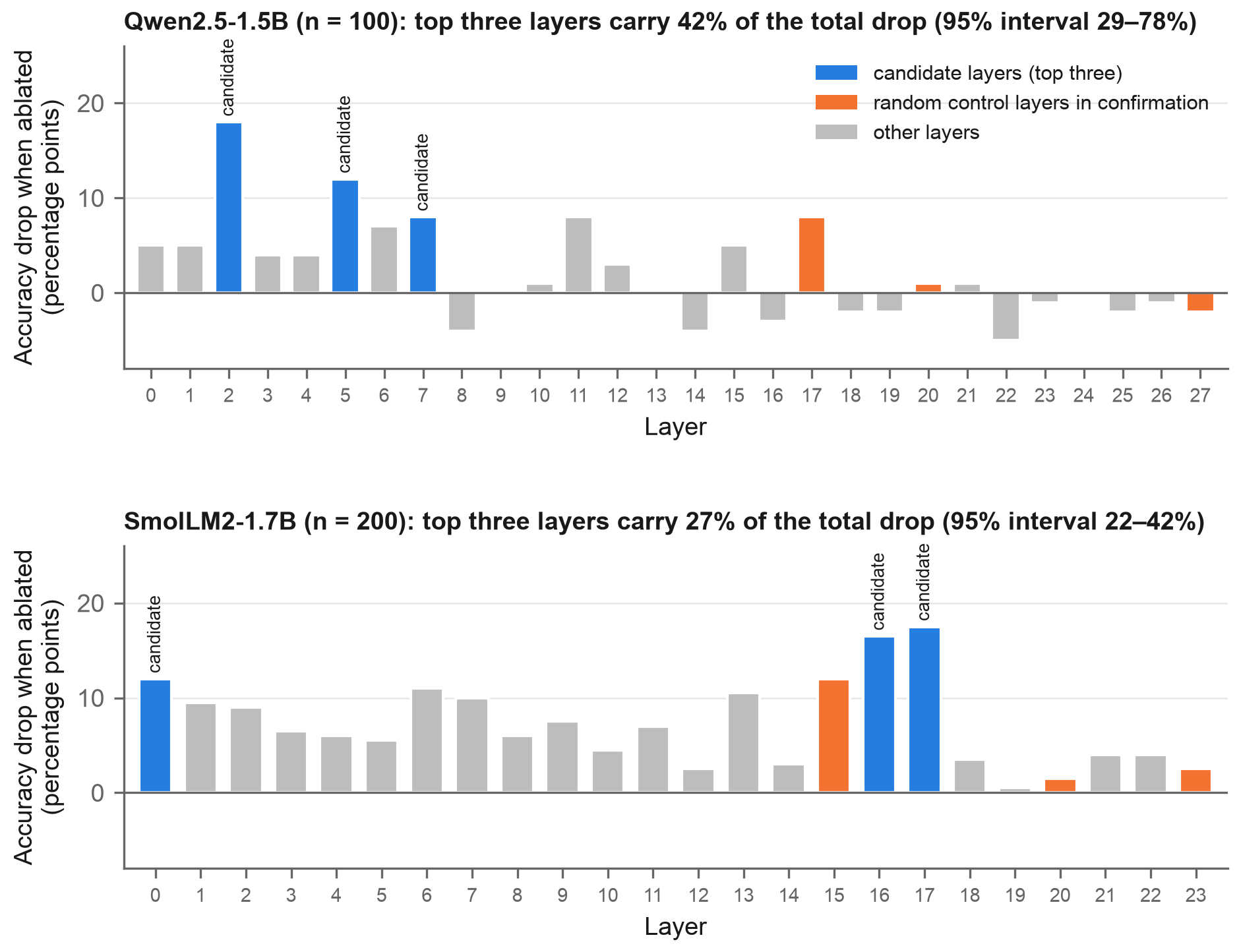}
\caption{\textbf{Fig 4. Layer ablation profiles show task-critical layers but no concentrated set.} Drop in accuracy (percentage points) when each layer was mean-ablated, for Qwen2.5-1.5B (top, n = 100 search questions) and SmolLM2-1.7B (bottom, n = 200). Blue bars are the three candidate layers; orange bars are the random layers used as controls in the confirmation step. Negative values mean accuracy rose when the layer was ablated.}
\end{figure}

Direct attribution and ablation disagreed in Qwen2.5-1.5B (Fig 5). Layers 20 to 27 carried 0.722 of the 0.779 summed direct contribution to the mean logit margin (93\%), yet ablating any one of them changed search accuracy by between $-$0.01 and +0.05. Localization conclusions are known to depend on the method used {[}23,25{]}. Layer 2 is early in the network, and disrupting an early layer probably harms most tasks. We therefore describe it as task-critical rather than specific to medicine.

\begin{figure}
\centering
\includegraphics[width=1\linewidth,height=\textheight,keepaspectratio,alt={Fig 5. Direct attribution and ablation point to different layers. Qwen2.5-1.5B. (A) Each layer's direct contribution to the logit margin of the correct answer, averaged over 300 search questions (bars show standard errors). (B) Drop in accuracy when each layer was ablated (n = 100). Layers 20 to 27 (blue) dominate direct attribution but have little effect when ablated.}]{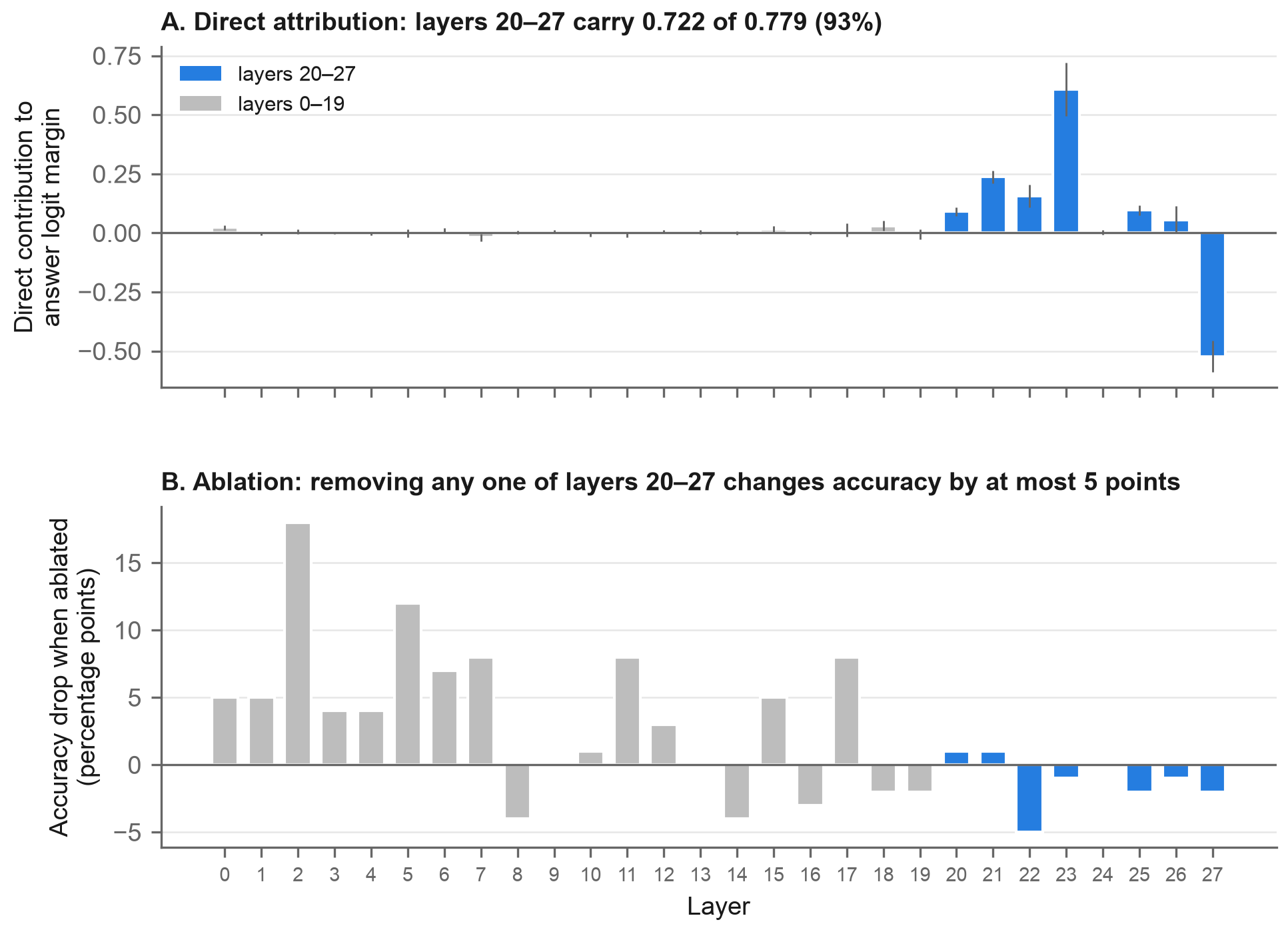}
\caption{\textbf{Fig 5. Direct attribution and ablation point to different layers.} Qwen2.5-1.5B. (A) Each layer's direct contribution to the logit margin of the correct answer, averaged over 300 search questions (bars show standard errors). (B) Drop in accuracy when each layer was ablated (n = 100). Layers 20 to 27 (blue) dominate direct attribution but have little effect when ablated.}
\end{figure}

\subsection{First round: no targeted edit outperformed random placement}\label{first-round-no-targeted-edit-outperformed-random-placement}

Table 1 reports every first-round edit. In Qwen2.5-1.5B, both targeted edits and two of the three random edits trained, and all four raised search accuracy from 0.43 to between 0.78 and 0.82. Held-out validate accuracy stayed within about 0.03 of the unedited 0.410 (Fig 6). The best targeted edit, at layer 2, gained 0.022 (95\% interval $-$0.012 to 0.056), just below $\\theta$ and with an interval that included zero. The best random control of the same type, at layer 6, gained 0.024, and the difference between the two was $-$0.002 ($-$0.036 to 0.032). Criterion (iv) was met for Qwen2.5-1.5B only because letter calibration produced no gain ($-$0.008; $-$0.038 to 0.020), which is not evidence in favour of the edit. In SmolLM2-1.7B, neither targeted edit trained even at the higher learning rate, so these results carry no information about localization, whereas a random edit at layer 5 trained and gained 0.024. All four targeted edits failed the decision rule (Fig 7).

\textbf{Table 1. First-round edits.}

\begin{longtable}[]{@{}lllllllll@{}}
\toprule\noalign{}
Model & Edit & Kind & Loss fell & Trained & Search & Validate & Validate gain (95\% interval) & MedMCQA change (95\% interval) \\
\midrule\noalign{}
\endhead
\bottomrule\noalign{}
\endlastfoot
Qwen2.5-1.5B & L2 MLP & Targeted & 29\% & Yes & 0.800 & 0.432 & 0.022 ($-$0.012 to 0.056) & 0.000 ($-$0.040 to 0.040) \\
Qwen2.5-1.5B & L7 MLP & Targeted & 33\% & Yes & 0.817 & 0.416 & 0.006 ($-$0.028 to 0.040) & $-$0.018 ($-$0.054 to 0.018) \\
Qwen2.5-1.5B & L6 MLP & Random & 28\% & Yes & 0.777 & 0.434 & 0.024 ($-$0.008 to 0.056) & $-$0.040 ($-$0.078 to $-$0.002) \\
Qwen2.5-1.5B & L15 MLP & Random & 23\% & Yes & 0.777 & 0.386 & $-$0.024 ($-$0.070 to 0.022) & $-$0.034 ($-$0.076 to 0.008) \\
Qwen2.5-1.5B & L24 MLP & Random & 3\% & No & 0.453 & 0.414 & 0.004 ($-$0.020 to 0.026) & $-$0.032 ($-$0.060 to $-$0.002) \\
SmolLM2-1.7B & L17 MLP & Targeted & 1\% & No & 0.367 & 0.384 & $-$0.002 ($-$0.026 to 0.022) & $-$0.018 ($-$0.048 to 0.012) \\
SmolLM2-1.7B & L17 attention & Targeted & 1\% & No & 0.350 & 0.382 & $-$0.004 ($-$0.036 to 0.028) & $-$0.018 ($-$0.044 to 0.008) \\
SmolLM2-1.7B & L5 MLP & Random & 22\% & Yes & 0.747 & 0.410 & 0.024 ($-$0.008 to 0.056) & $-$0.014 ($-$0.046 to 0.018) \\
SmolLM2-1.7B & L13 MLP & Random & 6\% & No & 0.503 & 0.354 & $-$0.032 ($-$0.068 to 0.004) & $-$0.048 ($-$0.082 to $-$0.014) \\
SmolLM2-1.7B & L23 MLP & Random & $-$1\% & No & 0.347 & 0.386 & 0.000 ($-$0.028 to 0.026) & $-$0.010 ($-$0.040 to 0.020) \\
SmolLM2-1.7B & L9 attention & Random & 10\% & Yes & 0.603 & 0.372 & $-$0.014 ($-$0.054 to 0.026) & $-$0.012 ($-$0.048 to 0.026) \\
SmolLM2-1.7B & L13 attention & Random & 5\% & No & 0.463 & 0.372 & $-$0.014 ($-$0.048 to 0.022) & $-$0.036 ($-$0.070 to $-$0.002) \\
SmolLM2-1.7B & L21 attention & Random & 1\% & No & 0.373 & 0.366 & $-$0.020 ($-$0.050 to 0.012) & $-$0.006 ($-$0.030 to 0.016) \\
\end{longtable}

Accuracies are proportions correct. Gains and changes are differences from the unedited model. Unedited accuracy: Qwen2.5-1.5B 0.430 (search), 0.410 (validate), 0.496 (MedMCQA); SmolLM2-1.7B 0.353, 0.386, 0.384. ``Loss fell'' is the relative fall in training loss from the first to the last epoch; an edit trained if it fell by at least 10\%.

\begin{figure}
\centering
\includegraphics[width=1\linewidth,height=\textheight,keepaspectratio,alt={Fig 6. No targeted edit beat random placement. Change in validate accuracy relative to the unedited model for all 22 edits, with 95\% (first round) or 99\% (second round) paired bootstrap intervals. Blue: targeted edits; orange: random-placement controls; open markers: edits whose training loss fell by less than 10\%. Dashed lines mark $\\pm$$\\theta$.}]{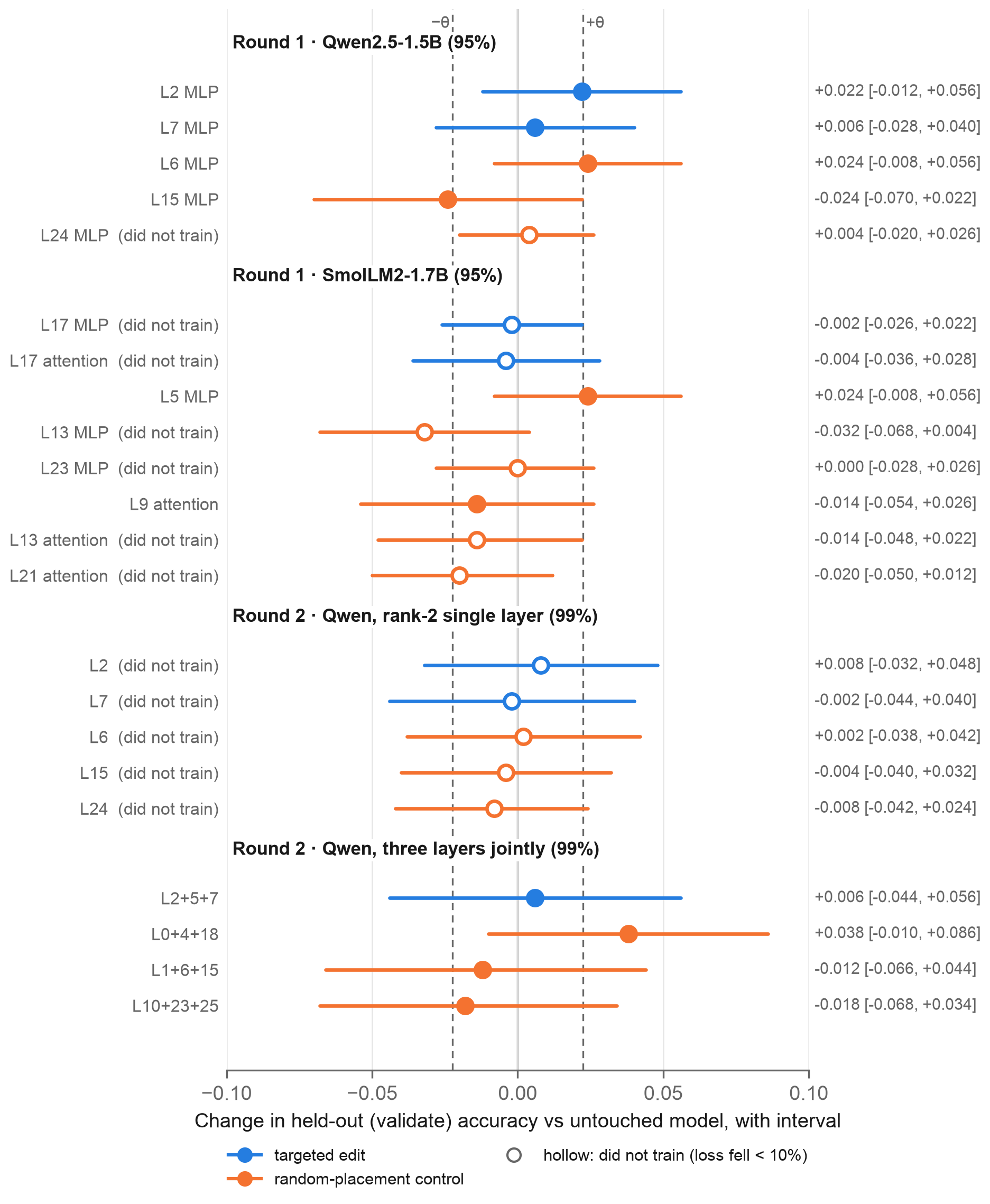}
\caption{\textbf{Fig 6. No targeted edit beat random placement.} Change in validate accuracy relative to the unedited model for all 22 edits, with 95\% (first round) or 99\% (second round) paired bootstrap intervals. Blue: targeted edits; orange: random-placement controls; open markers: edits whose training loss fell by less than 10\%. Dashed lines mark $\\pm$$\\theta$.}
\end{figure}

\subsection{Second round: smaller and wider edits gave the same result}\label{second-round-smaller-and-wider-edits-gave-the-same-result}

In variant A, none of the five rank-2, two-epoch edits trained under the 10\% rule. The loss of the layer 2 edit fell by 9.1\%, and the rule was applied as written. In variant B, all four three-layer edits trained, with training loss falling by 43\% to 61\%, and raised search accuracy to between 0.86 and 0.96. Their validate accuracy nevertheless ranged from 0.392 to 0.448, around the unedited 0.410 (Table 2; Fig 6). The targeted edit on layers 2, 5 and 7 gained 0.006 (99\% interval $-$0.044 to 0.056) and lowered MedMCQA accuracy by 0.032. One random set of layers (0, 4 and 18) gained 0.038 ($-$0.010 to 0.086). The difference between the targeted edit and this best random control was $-$0.032 ($-$0.082 to 0.016). None of these differences was significant, and none favoured the targeted edit. All three targeted edits failed the decision rule (Fig 7), so the locked test set was not scored.

\textbf{Table 2. Second-round edits on Qwen2.5-1.5B.}

\begin{longtable}[]{@{}lllllllll@{}}
\toprule\noalign{}
Variant & Kind & Layers & Loss fell & Trained & Search & Validate & Validate gain (99\% interval) & MedMCQA change (99\% interval) \\
\midrule\noalign{}
\endhead
\bottomrule\noalign{}
\endlastfoot
A (rank 2) & Targeted & 2 & 9\% & No & 0.533 & 0.418 & 0.008 ($-$0.032 to 0.048) & 0.018 ($-$0.028 to 0.064) \\
A (rank 2) & Targeted & 7 & 8\% & No & 0.530 & 0.408 & $-$0.002 ($-$0.044 to 0.040) & $-$0.014 ($-$0.054 to 0.028) \\
A (rank 2) & Random & 6 & 7\% & No & 0.530 & 0.412 & 0.002 ($-$0.038 to 0.042) & $-$0.028 ($-$0.072 to 0.014) \\
A (rank 2) & Random & 15 & 5\% & No & 0.493 & 0.406 & $-$0.004 ($-$0.040 to 0.032) & $-$0.046 ($-$0.086 to $-$0.008) \\
A (rank 2) & Random & 24 & 4\% & No & 0.457 & 0.402 & $-$0.008 ($-$0.042 to 0.024) & $-$0.046 ($-$0.090 to $-$0.002) \\
B (three layers) & Targeted & 2, 5, 7 & 61\% & Yes & 0.963 & 0.416 & 0.006 ($-$0.044 to 0.056) & $-$0.032 ($-$0.088 to 0.024) \\
B (three layers) & Random & 0, 4, 18 & 43\% & Yes & 0.860 & 0.448 & 0.038 ($-$0.010 to 0.086) & $-$0.040 ($-$0.098 to 0.016) \\
B (three layers) & Random & 1, 6, 15 & 60\% & Yes & 0.957 & 0.398 & $-$0.012 ($-$0.066 to 0.044) & $-$0.040 ($-$0.094 to 0.014) \\
B (three layers) & Random & 10, 23, 25 & 44\% & Yes & 0.877 & 0.392 & $-$0.018 ($-$0.068 to 0.034) & $-$0.008 ($-$0.054 to 0.036) \\
\end{longtable}

All edits act on MLP output matrices. Unedited accuracy as in Table 1.

\begin{figure}
\centering
\includegraphics[width=1\linewidth,height=\textheight,keepaspectratio,alt={Fig 7. Edits learned their training questions but not the held-out ones. Accuracy on the 300 training (search) questions against accuracy on held-out (validate) questions for every edit. Circles: first round; triangles: second round. Blue: targeted; orange: random; open markers: did not train. The cross marks the unedited model, the line its validate accuracy and the grey band $\\pm$$\\theta$.}]{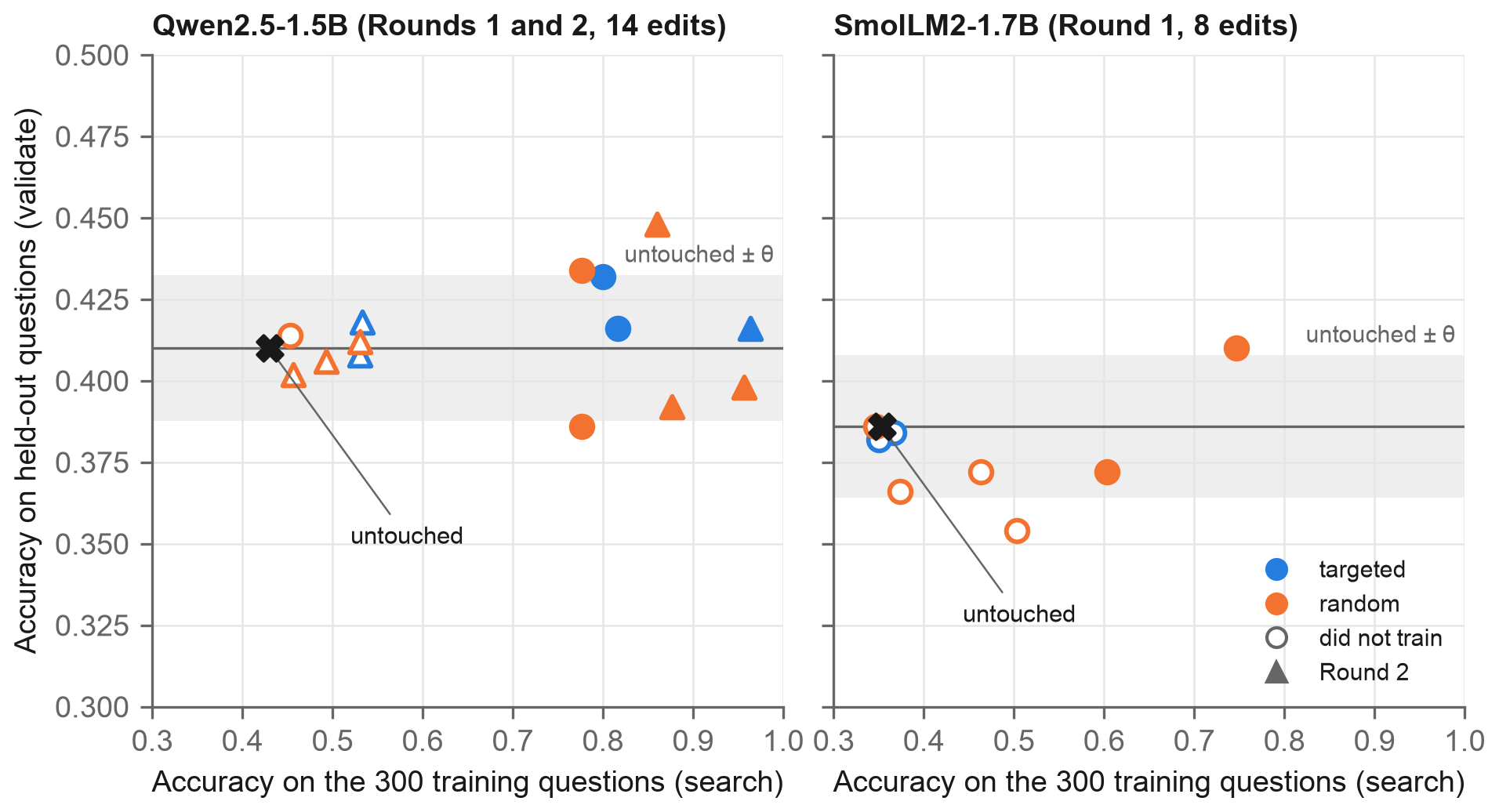}
\caption{\textbf{Fig 7. Edits learned their training questions but not the held-out ones.} Accuracy on the 300 training (search) questions against accuracy on held-out (validate) questions for every edit. Circles: first round; triangles: second round. Blue: targeted; orange: random; open markers: did not train. The cross marks the unedited model, the line its validate accuracy and the grey band $\\pm$$\\theta$.}
\end{figure}

\subsection{Every edit was exactly reversible}\label{every-edit-was-exactly-reversible}

For all 22 edits, removing the hook restored outputs and weights identical to those of the unedited model. Fig 8 summarises the decision rule for every targeted edit.

\begin{figure}
\centering
\includegraphics[width=1\linewidth,height=\textheight,keepaspectratio,alt={Fig 8. Every targeted edit failed the pre-registered decision rule. Each row is a targeted edit (R1: first round, 95\% intervals; R2: second round, 99\% intervals). Grey cells mark criteria that were not met. Criterion (v), that the edit trained, was added in the second round.}]{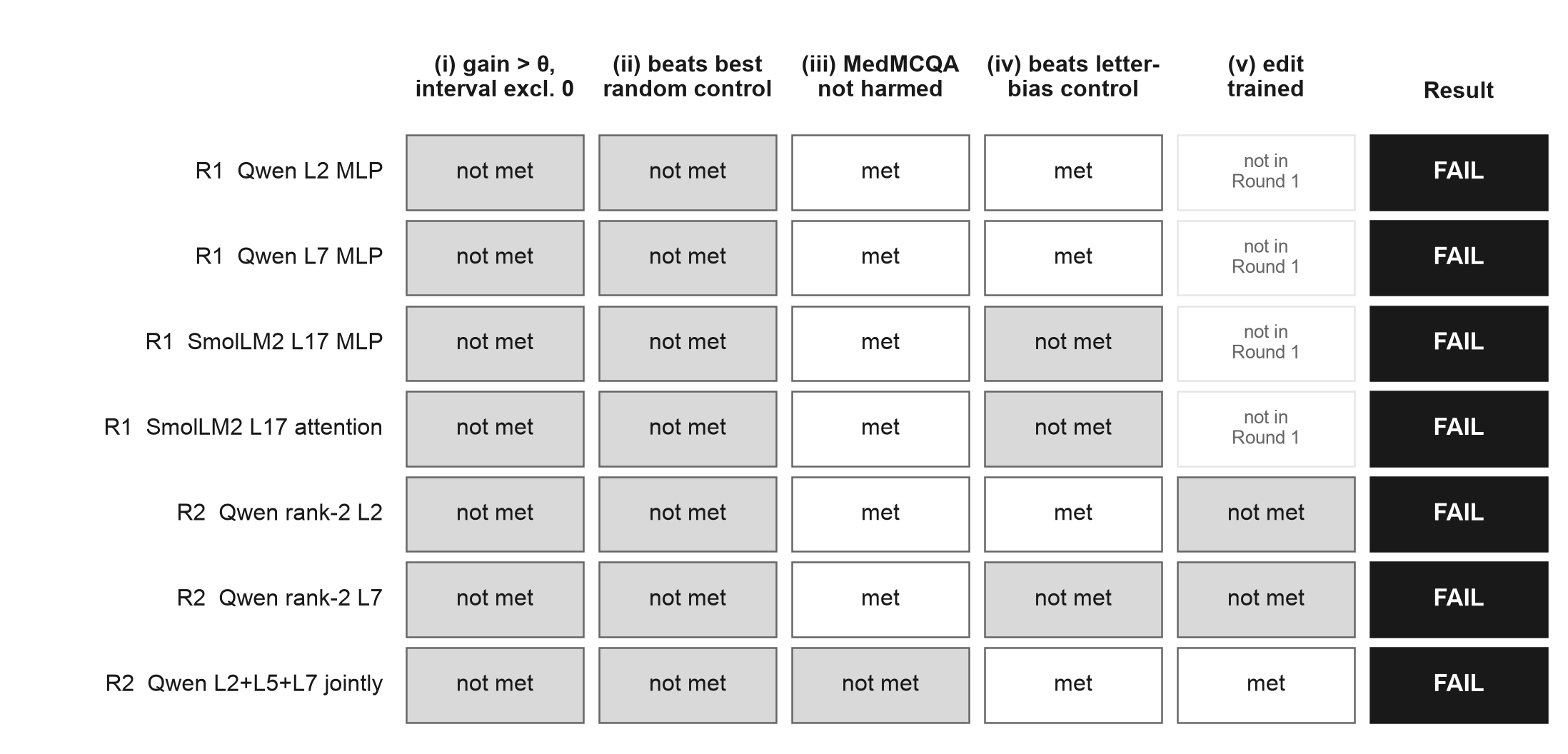}
\caption{\textbf{Fig 8. Every targeted edit failed the pre-registered decision rule.} Each row is a targeted edit (R1: first round, 95\% intervals; R2: second round, 99\% intervals). Grey cells mark criteria that were not met. Criterion (v), that the edit trained, was added in the second round.}
\end{figure}

\section{Discussion}\label{discussion}

Across two models, two rounds and 22 edits, an edit placed where ablation showed the task to be computed never outperformed the same edit placed at random. This agrees with findings for editing individual facts {[}20{]}, for unlearning {[}21{]} and for localized alignment {[}22{]}, and extends them to a task-level skill learned from a few hundred examples. A simple explanation fits the data. Ablation measures where removing information causes harm. A repair must add information that generalises, and nothing guarantees that the two happen in the same place. Layer 2 of Qwen2.5-1.5B illustrates the distinction: removing it was highly damaging, which marks it as necessary for many tasks, but it was not a privileged place to add medical knowledge.

The edits that learned did so by memorising. In Qwen2.5-1.5B, edits that trained raised accuracy on their 300 training questions by 35 to 53 percentage points but changed held-out accuracy by at most 4 points. Memorising a small training set is expected when a model has enough free parameters {[}36,37{]}, and memorisation has been reported to be common when language models are fine-tuned on medical benchmarks {[}38{]}. The smaller, shorter edit of the second round did not memorise, but it also did not learn enough to pass the training check. In the family of edits we tested, no setting both learned from 300 questions and generalised beyond them. This is a limit of the data regime as much as of the choice of location.

Small effects were difficult to detect. With $\\theta$ of about 0.022 and 500 validation questions, plausible effects of a few points sit near the limit of what the design could resolve {[}34,39{]}. A randomly placed edit that gained 0.038 shows how easily a single favourable run could be presented as a success, which is why we report every edit {[}40{]}. Interval estimates, rather than single best runs, are the appropriate basis for such claims {[}41{]}.

The study has limitations. It used two small base models, one examination format and one family of edits, with two ranks, two learning rates, two training lengths, one seed and one set of few-shot examples; results may not hold for larger or instruction-tuned models or for other tasks. The second round was designed after the first round's results were known. The rank-2 edits did not train under our rule, so that arm tests the rule more than the choice of layer. Collateral damage was measured on medical questions only. MedQA and MedMCQA are public and may appear in the models' pretraining data {[}42,43{]}, so absolute accuracy is not a measure of medical ability. The scorer change relaxed a threshold after seeing data, and floating-point arithmetic in bfloat16 can change outputs with batch configuration {[}44{]}; our self-agreement measurements bound this at about 3\% to 4\% of answers for SmolLM2-1.7B. Localization used coarse, whole-layer mean-ablation, and other ablation methods {[}24{]} or finer units may behave differently. Each edit was trained once, without repeats across seeds, and fine-tuning on few examples is known to vary between seeds {[}45,46{]}. Regularised edits {[}18{]}, larger training sets and larger models were not tested; each would need its own pre-registered comparison against random placement.

\section{Conclusions}\label{conclusions}

In a pre-registered test, low-rank edits placed at layers identified by localization did not improve small language models' accuracy on held-out medical examination questions more than identical edits at random layers. Edits that learned memorised their training questions rather than generalising. Studies that use localization to decide where to edit a model should compare against random placement of the same edit and should state their noise floor before claiming an improvement.

\section{Acknowledgments}\label{acknowledgments}

The authors used Claude (Anthropic), an AI assistant, to help write the analysis and figure code and to draft and edit the text of this manuscript. All study decisions were made by the authors, who checked all code, results, references and text and take full responsibility for the content.

\section{References}\label{references}

\begin{enumerate}
\def\labelenumi{\arabic{enumi}.}
\item
  Singhal K, Azizi S, Tu T, Mahdavi SS, Wei J, Chung HW, et al.~Large language models encode clinical knowledge. Nature. 2023;620(7972):172--80. doi:10.1038/s41586-023-06291-2
\item
  Singhal K, Tu T, Gottweis J, Sayres R, Wulczyn E, Amin M, et al.~Towards expert-level medical question answering with large language models. Nat Med. 2025;31(3):943--50. doi:10.1038/s41591-024-03423-7
\item
  Thirunavukarasu AJ, Ting DSJ, Elangovan K, Gutierrez L, Tan TF, Ting DSW. Large language models in medicine. Nat Med. 2023;29(8):1930--40. doi:10.1038/s41591-023-02448-8
\item
  Bedi S, Liu Y, Orr-Ewing L, Dash D, Koyejo S, Callahan A, et al.~Testing and Evaluation of Health Care Applications of Large Language Models: A Systematic Review. JAMA. 2025;333(4):319. doi:10.1001/jama.2024.21700
\item
  Qwen Team. Qwen2.5 Technical Report {[}Preprint{]}. arXiv; 2024. doi:10.48550/arXiv.2412.15115
\item
  Allal LB, Lozhkov A, Bakouch E, Martín Blázquez G, Penedo G, Tunstall L, et al.~SmolLM2: When Smol Goes Big -- Data-Centric Training of a Small Language Model {[}Preprint{]}. arXiv; 2025. doi:10.48550/arXiv.2502.02737
\item
  Labrak Y, Bazoge A, Morin E, Gourraud PA, Rouvier M, Dufour R. BioMistral: A Collection of Open-Source Pretrained Large Language Models for Medical Domains. In: Findings of the Association for Computational Linguistics ACL 2024; 2024. p.~5848--64. doi:10.18653/v1/2024.findings-acl.348
\item
  Meng K, Bau D, Andonian A, Belinkov Y. Locating and Editing Factual Associations in GPT. In: Advances in Neural Information Processing Systems 35; 2022. p.~17359--72. doi:10.52202/068431-1262
\item
  Dai D, Dong L, Hao Y, Sui Z, Chang B, Wei F. Knowledge Neurons in Pretrained Transformers. In: Proceedings of the 60th Annual Meeting of the Association for Computational Linguistics (Volume 1: Long Papers); 2022. p.~8493--502. doi:10.18653/v1/2022.acl-long.581
\item
  Geva M, Schuster R, Berant J, Levy O. Transformer Feed-Forward Layers Are Key-Value Memories. In: Proceedings of the 2021 Conference on Empirical Methods in Natural Language Processing; 2021. p.~5484--95. doi:10.18653/v1/2021.emnlp-main.446
\item
  Wang K, Variengien A, Conmy A, Shlegeris B, Steinhardt J. Interpretability in the Wild: a Circuit for Indirect Object Identification in GPT-2 small. In: International Conference on Learning Representations; 2023. doi:10.48550/arXiv.2211.00593
\item
  Conmy A, Mavor-Parker A, Lynch A, Heimersheim S, Garriga-Alonso A. Towards Automated Circuit Discovery for Mechanistic Interpretability. In: Advances in Neural Information Processing Systems 36; 2023. p.~16318--52. doi:10.52202/075280-0719
\item
  Meng K, Sharma AS, Andonian A, Belinkov Y, Bau D. Mass-Editing Memory in a Transformer. In: International Conference on Learning Representations; 2023. doi:10.48550/arXiv.2210.07229
\item
  Yao Y, Wang P, Tian B, Cheng S, Li Z, Deng S, et al.~Editing Large Language Models: Problems, Methods, and Opportunities. In: Proceedings of the 2023 Conference on Empirical Methods in Natural Language Processing; 2023. p.~10222--40. doi:10.18653/v1/2023.emnlp-main.632
\item
  Hu EJ, Shen Y, Wallis P, Allen-Zhu Z, Li Y, Wang S, et al.~LoRA: Low-Rank Adaptation of Large Language Models. In: International Conference on Learning Representations; 2022. doi:10.48550/arXiv.2106.09685
\item
  Ding N, Qin Y, Yang G, Wei F, Yang Z, Su Y, et al.~Parameter-efficient fine-tuning of large-scale pre-trained language models. Nat Mach Intell. 2023;5(3):220--35. doi:10.1038/s42256-023-00626-4
\item
  Aghajanyan A, Gupta S, Zettlemoyer L. Intrinsic Dimensionality Explains the Effectiveness of Language Model Fine-Tuning. In: Proceedings of the 59th Annual Meeting of the Association for Computational Linguistics and the 11th International Joint Conference on Natural Language Processing (Volume 1: Long Papers); 2021. p.~7319--28. doi:10.18653/v1/2021.acl-long.568
\item
  Gu JC, Xu HX, Ma JY, Lu P, Ling ZH, Chang KW, et al.~Model Editing Harms General Abilities of Large Language Models: Regularization to the Rescue. In: Proceedings of the 2024 Conference on Empirical Methods in Natural Language Processing; 2024. p.~16801--19. doi:10.18653/v1/2024.emnlp-main.934
\item
  Biderman D, Portes J, Gonzalez Ortiz JJ, Paul M, Greengard P, Jennings C, et al.~LoRA Learns Less and Forgets Less. In: Transactions on Machine Learning Research; 2024. doi:10.48550/arXiv.2405.09673
\item
  Hase P, Bansal M, Kim B, Ghandeharioun A. Does Localization Inform Editing? Surprising Differences in Causality-Based Localization vs.~Knowledge Editing in Language Models. In: Advances in Neural Information Processing Systems 36; 2023. p.~17643--68. doi:10.52202/075280-0774
\item
  Lee H, Hwang U, Lim H, Kim T. Does Localization Inform Unlearning? A Rigorous Examination of Local Parameter Attribution for Knowledge Unlearning in Language Models. In: Proceedings of the 2025 Conference on Empirical Methods in Natural Language Processing; 2025. p.~21868--80. doi:10.18653/v1/2025.emnlp-main.1109
\item
  Wang Z, Veitch V. Does Editing Provide Evidence for Localization? {[}Preprint{]}. arXiv; 2025. doi:10.48550/arXiv.2502.11447
\item
  Zhang F, Nanda N. Towards Best Practices of Activation Patching in Language Models: Metrics and Methods. In: International Conference on Learning Representations; 2024. doi:10.48550/arXiv.2309.16042
\item
  Li M, Janson L. Optimal ablation for interpretability. In: Advances in Neural Information Processing Systems 37; 2024. p.~109233--82. doi:10.52202/079017-3468
\item
  Makelov A, Lange G, Nanda N. Is This the Subspace You Are Looking for? An Interpretability Illusion for Subspace Activation Patching. In: International Conference on Learning Representations; 2024. doi:10.48550/arXiv.2311.17030
\item
  Lee Y, Chen AS, Tajwar F, Kumar A, Yao H, Liang P, et al.~Surgical Fine-Tuning Improves Adaptation to Distribution Shifts. In: International Conference on Learning Representations; 2023. doi:10.48550/arXiv.2210.11466
\item
  Wei C, Shu Y, He YT, Yu F. Flexora: Flexible Low-Rank Adaptation for Large Language Models. In: Proceedings of the 63rd Annual Meeting of the Association for Computational Linguistics (Volume 1: Long Papers); 2025. p.~14643--82. doi:10.18653/v1/2025.acl-long.713
\item
  van Miltenburg E, van der Lee C, Krahmer E. Preregistering NLP research. In: Proceedings of the 2021 Conference of the North American Chapter of the Association for Computational Linguistics: Human Language Technologies; 2021. p.~613--23. doi:10.18653/v1/2021.naacl-main.51
\item
  Jin D, Pan E, Oufattole N, Weng WH, Fang H, Szolovits P. What Disease Does This Patient Have? A Large-Scale Open Domain Question Answering Dataset from Medical Exams. Appl Sci (Basel). 2021;11(14):6421. doi:10.3390/app11146421
\item
  Pal A, Umapathi LK, Sankarasubbu M. MedMCQA: A Large-scale Multi-Subject Multi-Choice Dataset for Medical domain Question Answering. In: Proceedings of Machine Learning Research; 2022. doi:10.48550/arXiv.2203.14371
\item
  Hendrycks D, Burns C, Basart S, Zou A, Mazeika M, Song D, et al.~Measuring Massive Multitask Language Understanding {[}Preprint{]}. arXiv; 2020. doi:10.48550/arXiv.2009.03300
\item
  Zheng C, Zhou H, Meng F, Zhou J, Huang M. Large Language Models Are Not Robust Multiple Choice Selectors. In: International Conference on Learning Representations; 2024. doi:10.48550/arXiv.2309.03882
\item
  Zhao TZ, Wallace E, Feng S, Klein D, Singh S. Calibrate Before Use: Improving Few-shot Performance of Language Models {[}Preprint{]}. arXiv; 2021. doi:10.48550/arXiv.2102.09690
\item
  Miller E. Adding Error Bars to Evals: A Statistical Approach to Language Model Evaluations {[}Preprint{]}. arXiv; 2024. doi:10.48550/arXiv.2411.00640
\item
  Sclar M, Choi Y, Tsvetkov Y, Suhr A. Quantifying Language Models' Sensitivity to Spurious Features in Prompt Design or: How I learned to start worrying about prompt formatting. In: International Conference on Learning Representations; 2024. doi:10.48550/arXiv.2310.11324
\item
  Zhang C, Bengio S, Hardt M, Recht B, Vinyals O. Understanding deep learning (still) requires rethinking generalization. Commun ACM. 2021;64(3):107--15. doi:10.1145/3446776
\item
  Carlini N, Ippolito D, Jagielski M, Lee K, Tramer F, Zhang C. Quantifying Memorization Across Neural Language Models. In: International Conference on Learning Representations; 2023. doi:10.48550/arXiv.2202.07646
\item
  Li A, Qian L, Du M, Yin Y, Hu Y, Sun Z, et al.~Memorization in Large Language Models in Medicine: Prevalence, Characteristics, and Implications. Nat Commun. 2026;17(1):7729. doi:10.1038/s41467-026-73779-6
\item
  Card D, Henderson P, Khandelwal U, Jia R, Mahowald K, Jurafsky D. With Little Power Comes Great Responsibility. In: Proceedings of the 2020 Conference on Empirical Methods in Natural Language Processing (EMNLP); 2020. p.~9263--74. doi:10.18653/v1/2020.emnlp-main.745
\item
  Leech G, Vazquez JJ, Kupper N, Yagudin M, Aitchison L. Questionable practices in machine learning {[}Preprint{]}. arXiv; 2024. doi:10.48550/arXiv.2407.12220
\item
  Agarwal R, Schwarzer M, Castro PS, Courville A, Bellemare MG. Deep Reinforcement Learning at the Edge of the Statistical Precipice. In: Advances in Neural Information Processing Systems 34; 2021. doi:10.48550/arXiv.2108.13264
\item
  Magar I, Schwartz R. Data Contamination: From Memorization to Exploitation. In: Proceedings of the 60th Annual Meeting of the Association for Computational Linguistics (Volume 2: Short Papers); 2022. p.~157--65. doi:10.18653/v1/2022.acl-short.18
\item
  Sainz O, Campos J, García-Ferrero I, Etxaniz J, Lopez de Lacalle O, Agirre E. NLP Evaluation in trouble: On the Need to Measure LLM Data Contamination for each Benchmark. In: Findings of the Association for Computational Linguistics: EMNLP 2023; 2023. p.~10776--87. doi:10.18653/v1/2023.findings-emnlp.722
\item
  Yuan J, Li H, Ding X, Xie W, Li YJ, Zhao W, et al.~Understanding and Mitigating Numerical Sources of Nondeterminism in LLM Inference. In: Advances in Neural Information Processing Systems 38; 2025. p.~188045--77. doi:10.52202/085713-5653
\item
  Mosbach M, Andriushchenko M, Klakow D. On the Stability of Fine-tuning BERT: Misconceptions, Explanations, and Strong Baselines. In: International Conference on Learning Representations; 2021. doi:10.48550/arXiv.2006.04884
\item
  Zhang T, Wu F, Katiyar A, Weinberger KQ, Artzi Y. Revisiting Few-sample BERT Fine-tuning. In: International Conference on Learning Representations; 2021. doi:10.48550/arXiv.2006.05987
\end{enumerate}

\section{Supporting information}\label{supporting-information}

\textbf{S1 File. Pre-registration.} The frozen pre-registration and all six dated amendments.

\textbf{S2 File. Per-edit results.} Scores, intervals and training histories for all 22 edits, and the per-layer localization results, in machine-readable form.

\end{document}